\documentclass{article}

\usepackage{microtype}
\usepackage{graphicx}
\usepackage{subfigure}
\usepackage{booktabs}
\usepackage{hyperref}

\usepackage[accepted]{mlsys2025}

\usepackage{amsmath}
\usepackage{xspace}
\usepackage{multirow}
\usepackage{enumitem}
\usepackage{caption}
\usepackage{pythonhighlight}
\usepackage{pifont}

\newcommand{\cmark}{\ding{51}} 
\newcommand{\xmark}{\ding{55}}

\definecolor{OliveGreen}{rgb}{0.23,0.37,0.17}
\definecolor{Maroon}{rgb}{0.50,0.00,0.00}

\newcommand{\tool}{\textit{\mbox{Aevum}}\xspace}

\newcommand{\violation}{inference integrity violations\xspace}
\newcommand{\Violation}{Inference integrity violations\xspace}

\newcommand{\ie}{\emph{i.e.,}\xspace}

\newcommand{\eg}{\emph{e.g.,}\xspace}

\begin{document}

\twocolumn[
\mlsystitle{Aevum: Accurate and Scalable Verification of LLM Inference via Deterministic Replay}

\begin{mlsysauthorlist}
\mlsysauthor{You-Liang Huang}{bu}
\mlsysauthor{Yi Pan}{ucb}
\mlsysauthor{Cheng Tan}{neu}
\mlsysauthor{Yigong Hu}{bu}
\end{mlsysauthorlist}

\mlsysaffiliation{bu}{Boston University}
\mlsysaffiliation{ucb}{University of California, Berkeley}
\mlsysaffiliation{neu}{Northeastern University}

\mlsyskeywords{large language model inference, verification, deterministic replay}

\vskip 0.3in
\begin{abstract}
Cloud platforms have become the primary infrastructure for deploying and
serving large language models.
However, service providers may deviate from client-specified settings
during inference while still generating seemingly correct results.
Although proof-based and recomputation-based verification approaches exist,
prohibitive proof-generation costs and substantial replay overhead make
broad verification coverage expensive.
This lack of efficient, scalable verification limits clients' ability to
audit whether inference was executed as agreed.
We present \tool, a framework for accurate and scalable verification of LLM inference integrity through deterministic replay. \tool reduces recomputation costs by replacing token-by-token model re-execution with a single prefill pass and selectively replaying computation regions from their required boundary states. Its shared runtime coordinates verification policies with complementary resource demands to improve throughput, while reducing provider overhead through shared evidence collection and asynchronous state transfer that preserve static CUDA Graph execution.
We evaluate \tool's detection coverage, online serving overhead, and
trusted-server scalability. Results show that \tool outperforms existing verification methods, and its full verification can achieve about $10\times$ speed-up regarding verification throughput against existing recomputation-based verification.

\end{abstract}
]

\makeatletter
\renewcommand{\printAffiliationsAndNotice}[1]{%
    \stepcounter{@affiliationcounter}%
    {\let\thefootnote\relax
    \footnotetext{%
        \raggedright
        \noindent
        \hspace*{-\footnotesep}%
        \ifdefined\isaccepted #1\fi%
        \forloop{@affilnum}{1}
        {\value{@affilnum} < \value{@affiliationcounter}}{%
            \ifnum\value{@affilnum}=2
                ;\,%
            \fi
            \ifnum\value{@affilnum}=3
                ;\newline
            \fi
            \textsuperscript{\arabic{@affilnum}}%
            \csname @affilname\the@affilnum\endcsname%
        }.%
    }}%
}
\makeatother
\printAffiliationsAndNotice{}

\section{Introduction}

In modern cloud computing, LLM inference is increasingly offered through Model-as-a-Service
(MaaS), where clients access models hosted by third-party providers,
either directly through cloud providers~\citep{claude,gemini,gpt4}
or through third-party LLM routing
platforms~\citep{frugalgpt,routellm,openrouter}.
Clients specify the model, configuration, and inputs, and the provider
executes inference and returns the results.
In this setting, clients have limited visibility into the provider's
execution, making it difficult to verify whether inference follows
client-specified settings.

Providers may fail to execute inference faithfully for a variety
of reasons. For example, a routing platform could deliberately
substitute a cheaper model to reduce costs~\citep{TOPLOC}, while a bug
in model implementation could
cause incorrect token selection~\citep{anthropic-inference-postmortem}.
In this paper, we define \emph{\violation} as cases where the provider
fails to execute inference according to client-specified settings.
\Violation are not the same as bugs or attacks: they concern whether
inference follows client-specified settings, whereas bugs and attacks are possible
causes~\citep{ekka,ml-exray}.



Existing approaches to verifying LLM inference integrity broadly fall
into two categories: proof-based verification and recomputation-based
verification.
Proof-based approaches require the provider to generate cryptographic proofs
that inference follows the specified computation, which the client can
verify~\citep{zkml,zeno,zkLLM,spain2026,DeepProve}.
While these approaches provide strong integrity guarantees, proof generation
can incur substantial computational overhead, limiting their practicality
for large-scale inference services.
Recomputation-based verification instead re-executes selected computations
on a trusted server and compares the results with those recorded during
the provider's execution~\citep{TOPLOC,AFTUNE}.
The amount of recomputation can be adjusted by choosing which computations
to check and how frequently to check them.
This ability to check internal execution while controlling verification
work makes recomputation a promising approach to verifying LLM inference
integrity at scale.
 
While recomputation-based approaches can reduce verification overhead,
they suffer from low accuracy due to LLM inference nondeterminism.
Achieving deterministic inference is difficult in practice: even when
inference runs on the same hardware with the same model and input, the numerical variation can still happens~\citep{thinking-machine-batch-invariant}.
Approaches such as AFTUNE and TAO accommodate these differences through
tolerance-based checks, which accept discrepancies within specified
numerical bounds~\citep{AFTUNE,TAO}.
As a result, subtle violations can escape detection when their effects overlap
with accepted numerical variation.
Moreover, replaying the selected computations consumes additional resources
on the trusted server.
At a given verification coverage, high replay costs limit verification
throughput and the number of provider servers that a single trusted server
can support.

We address these limitations with \tool, a framework for accurate and
scalable verification of LLM inference through deterministic recomputation.
\tool deploys a verifier on a trusted server to deterministically replay inference and checks whether its
results exactly match the provider's results. If not, it reports an error.
To enable deterministic replay, \tool first matches the provider's model,
computational configuration, and input.
However, these conditions alone do not ensure identical execution results.
Prior work identifies batch composition and sampling randomness as two key
sources of nondeterminism in LLM
inference~\citep{thinking-machine-batch-invariant}.
\tool therefore uses batch-invariant kernels and reproduces sampling with
the same parameters and corresponding random-number sequence.

\begin{figure}[t]
  \centering
  \includegraphics[width=\columnwidth]{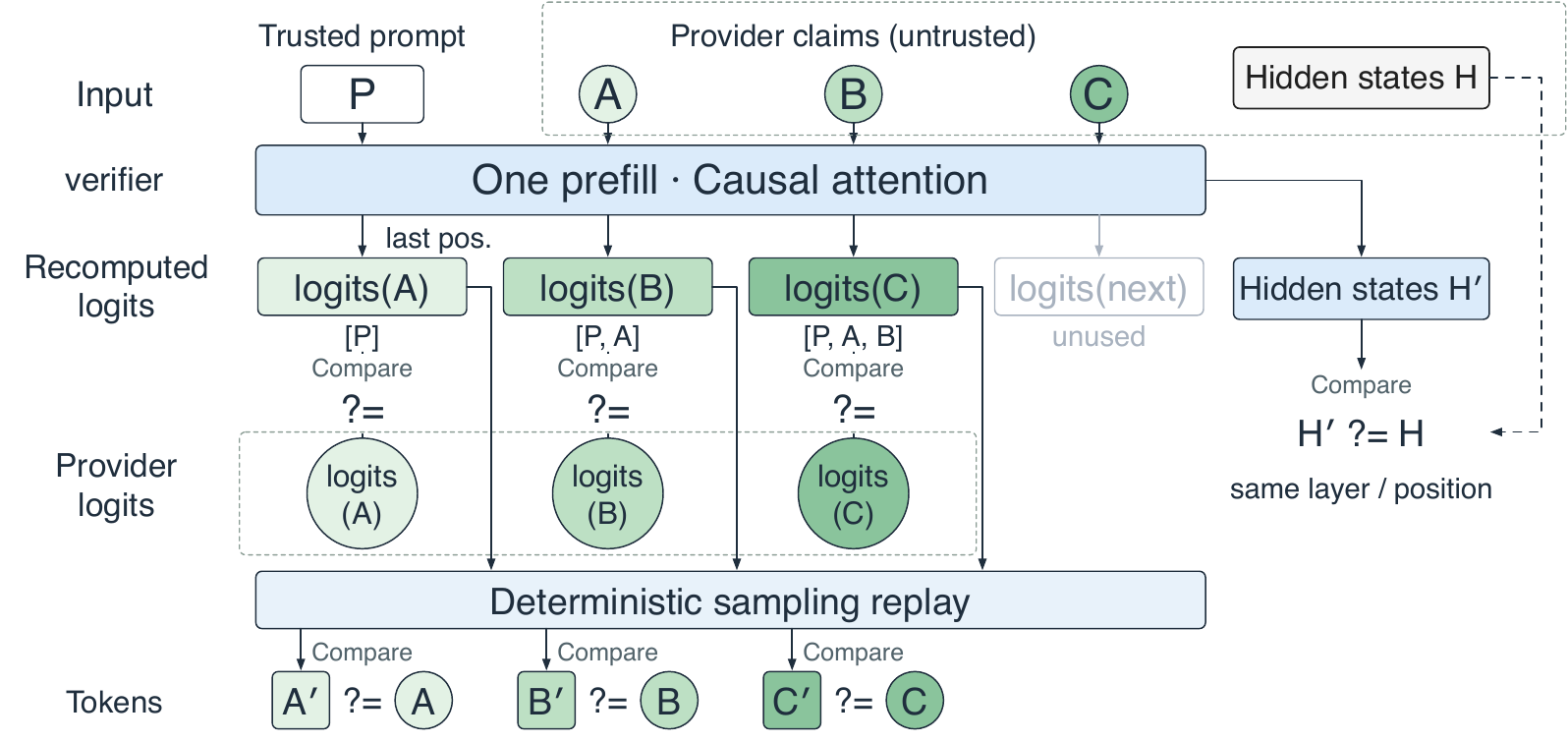}
  \caption{Verification with one prefill pass. Given the prompt $P$ and
  returned tokens $(A,B,C)$, the verifier recomputes hidden states and
  next-token logits.}
  \label{fig:prefill-verification}
  \vspace{-1.5em}
\end{figure}

One key challenge is enabling the \tool verifier to accurately reproduce
inference results at low cost.
Naively rerunning the inference process incurs high verification cost.
First, \tool replaces token-by-token model execution with a single prefill pass.
Our observation is that prefill computes the next-token logits at each
position using only that token and its preceding tokens. The verifier can therefore recompute and compare these logits with the
provider's corresponding logits without rerunning the model separately
for each generated token.
For example, as shown in Figure~\ref{fig:prefill-verification}, given a
prompt $P$ and the provider's returned tokens $(A, B, C)$, the verifier
feeds $(P, A, B, C)$ into the agreed model at once.
The outputs at the last prompt position, $A$, and $B$ provide the logits
for predicting $A$, $B$, and $C$, respectively.
It can also deterministically replay sampling from the recomputed logits
and compare the resulting tokens with those returned by the provider.
Thus,the provider’s untrusted token sequence is used to guide the verifier in recomputing logits, eliminating the need for token-by-token decoding.

Second, \tool selectively replays regions of inference execution to reduce
verification cost.
Our observation is that the internal states of a contiguous region of layers and tokens are deterministic functions of its required boundary states.
This allows a selected region to be replayed without re-executing the
preceding computations.
\tool obtains the required boundary states, including hidden states, from
the provider and uses them as inputs to replay the region on the verifier.
However, choosing which regions to verify is important: naive random
sampling may miss regions that reveal the targeted violations.
Our study of 45 real-world cases (\S~\ref{sec:integrity-violations})
shows that different inference regions have different value for detecting
violations, depending on the violation type.
For example, reusing KV caches from an incompatible prefix can cause
discrepancies in early-layer hidden states, making these layers useful
targets for detecting such violations.
\tool therefore allows developers to define policies for different violation
types, specifying verification regions and checking methods, while providing
shared execution mechanisms to execute these policies.



\tool improves verification throughput by scheduling different verification
policies within a shared runtime.
The choice of verification policy depends on the type of integrity violation
being checked.
\tool provides two verification policies: hidden-state comparison and
sampling replay.
Hidden-state comparison requires forward computation up to the selected
layers, whereas sampling replay requires reproducing
sampling decisions to compare the resulting tokens with those returned by
the provider.
For either policy, reusing the provider's KV cache can reduce recomputation
by skipping prefill over the prefix, at the cost of transferring and storing
the cache.
These operations place different demands on compute, memory, and
communication resources: sampling replay is memory-bound, while prefill
recomputation is compute-bound.
\tool schedules operations to execute
concurrently, improving resource utilization and verification throughput.

Meanwhile, \tool must also reduce provider-side overhead.
Recomputation-based verification requires the provider to produce binding
evidence during normal execution, introducing additional recording and
communication overhead.
\tool reduces this overhead by limiting the amount of evidence the provider
must produce.
Its runtime aggregates evidence requirements across policies and shares
common data, avoiding duplicate recording and transmission.
However, naively instrumenting the provider's inference code to collect
policy-requested states introduces conditional branches that change which
GPU operations are executed.
This makes the execution structure depend on the active policy, preventing
the provider from using serving optimizations that require a static CUDA Graph.
\tool therefore introduces a \texttt{state\_copy} operator, inserted after each
model layer, that internally determines whether to copy the state.
The \texttt{state\_copy} operator also transfers data asynchronously, keeping
data transfer off the critical path of online inference.

Our evaluation measures how effectively \tool detects the targeted
violations and how efficiently it executes user-defined verification
policies. \tool's full verification can detect all collected types of integrity violations with no false positives while achieving about $10\times$ speed-up against AFTUNE. Certain policies tailored for specific violations can achieve about $175\times$ speed-up in terms of verification throughput against the provider-side throughput.

In summary, this paper makes the following contributions:
\begin{itemize}[nosep]
  \item We propose a verification-region abstraction that enables
        exact replay of selected inference computations and separates
        verification policies from execution mechanisms.
  \item We develop \tool, a verification runtime that reduces online serving overhead
        and trusted-server resource costs through reusable state
        collection, shared recomputation, and resource-aware scheduling.
  \item We demonstrate \tool's detection coverage, serving efficiency,
        and verifier scalability across models and verification policies.
\end{itemize}

\section{Background and Motivation}
\label{sec:motivation}

\subsection{LLM Inference and Deterministic Replay}
\label{sec:inference-replay}

LLM inference processes an input prompt and generates tokens through model
computation and token selection.
This process consists of two phases: prefill and decode.
During prefill, the model processes the tokenized prompt in parallel through
successive layers, computing hidden states and caching attention keys and
values as the KV cache.
The final hidden state at the last prompt position is projected to logits,
which the sampler uses to select the next token according to the specified
generation rules.
Each decode step processes the newly generated token, reuses and extends
the KV cache with its per-layer keys and values, and computes logits for
the next token selection.
Generation continues until a stopping condition is met, such as an
end-of-sequence token or the maximum generation length.

Executions of the same model on the same input can produce different results
because of differences in numerical computation and sampling randomness.
Floating-point addition is not associative, so changing the order of
reductions can change numerical results.
Dynamic batching changes input shapes, which can cause GPU kernels to
select different computational paths or reduction orders and produce
different results for the same request.
Differences in hardware, numerical precision, or kernel implementations
can also change results across execution configurations~\citep{bit-exact}.
Even with identical logits and sampling parameters, different
pseudorandom-number sequences can lead to different token selections.

Batch-invariant computation eliminates batching-induced numerical
differences by keeping each request's numerical results independent
of batch composition~\citep{thinking-machine-batch-invariant}.
It achieves this through kernel implementations whose reduction strategies
remain consistent across changes in batch size and
composition.
This allows serving and replay to use different batches without introducing
numerical discrepancies solely due to batching.
Exact replay additionally requires compatible hardware and numerical
implementations, the same computational inputs and execution state, and,
for sampling, matching sampling parameters and the corresponding
pseudorandom-number sequence.
Enforcing batch invariance can restrict shape-dependent kernel optimizations
and thus increase inference costs.
This cost is distinct from the additional overhead of collecting execution
states and performing verification.

\subsection{Inference Integrity Violations}
\label{sec:integrity-violations}
An inference integrity violation occurs when a provider executes inference
in a way that violates its agreement with the client.
The agreement includes the model, computational configuration, input,
and token-generation rules.
An execution can violate this agreement even if it completes normally
and produces plausible or higher-quality outputs.

To characterize inference integrity violations, we collected and manually reviewed 45 cases, assigning each case to one primary category.
These cases come from user reports, media coverage of real production incidents, as well as investigations and audits from third-parties.
In which cases are manually checked and we exclude cases where violations arise from workload-independent bugs in the inference system itself, as these cases belong to the defect of the inference system, not a violation of inference integrity.
Although the collected cases cannot indicate the prevalence of integrity violations in deployed services, they still can reflect the diversity of integrity violations to some extent.


Table~\ref{tab:violation-types} summarizes six main categories of inference
integrity violations.
Model mismatch involves substituting a model or model version without
the client's authorization.
Configuration mismatch involves disregarding the specified serving
configuration, such as performing reasoning when the client has
explicitly disabled it.
Input mismatch involves unauthorized truncation or modification of
the request's input.
KV-cache state mismatch involves reusing cached keys and values that
do not match the request's required context.
Computation mismatch involves incorrectly executing model operations,
such as skipping layers or altering intermediate results.
Token selection mismatch involves departing from the agreed sampling
procedure or modifying the selected tokens.

\begin{table}[t]
  \centering
  \small
  \setlength{\tabcolsep}{4pt}
  \renewcommand{\arraystretch}{1.15}
  \caption{Real-world cases of LLM integrity violations.}
  \vspace{-1em}
  \label{tab:violation-types}
  \begin{tabular}{@{}p{0.26\columnwidth}p{0.03\columnwidth}p{0.64\columnwidth}@{}}
    \toprule
    Type & \# & example \\
    \midrule
    {\raggedright Model mismatch\par} & 8 &
    The client requests model A, but the provider substitutes a different
    model B. \\
    \addlinespace
    {\raggedright Configuration mismatch\par} & 10 &
    The provider mis-routes requests to an inferior device pool. \\
    \addlinespace
    {\raggedright Token selection mismatch\par} & 6 &
    The provider replaces a token selected by the agreed sampling procedure
    with a different token. \\
    \addlinespace
    {\raggedright Computation mismatch\par} & 3 &
    The provider skips a layer required by the agreed model. \\
    \addlinespace
    {\raggedright KV-cache state mismatch\par} & 12 &
    The provider reuses keys and values computed from a different prefix
    than the request's actual prefix. \\
    \addlinespace
    {\raggedright Input mismatch\par} & 3 &
    The client submits a full prompt, but the provider truncates its prefix
    without authorization. \\
    \addlinespace
    {\raggedright Other\par} & 3 &
    Some generated tokens are lost during streaming delivery to the client. \\
    \midrule
    Total & 45 & \\
    \bottomrule
  \end{tabular}
\vspace{-1em}
\end{table}

Verifying different types of inference integrity violations requires checks tailored to the execution properties they violate.
For example, detecting token tampering requires checking token selection
against the agreed sampling procedure, whereas detecting KV-cache mismatch
requires checking cached states against the request's expected context.
Even an appropriate check can miss a violation if it does not cover
the affected computations or requests.
These differences create a trade-off between detection coverage and
verification cost: under the same checking mechanism, broader coverage
generally requires more verification work.

\subsection{Verification Trade-offs}
\label{sec:verification-tradeoffs}
Different sizes of verification regions and checking methods have different capabilities and costs.
If a verification method only checks the model's outputs or certain execution states, it can have good runtime performance, but its capabilities for verification are limited.
On the contrary, a method that deterministically recomputes all tokens from token ids to sampling replay provides the strongest verification strength but comes with the highest cost.
Concerning the diversity of violations, coordinating different verification methods (\eg checking outputs and execution states following a certain policy) can strike a good balance between strength and cost.


For output-based verification, such as LLMmap~\citep{LLMmap}, it carefully crafts a group of prompts as probes to capture the differences in LLM behavior for recognition.
LLMmap does not incur much cost for model serving and verification, where it only requires natural language text returned by the model for model recognition.
However, the coarse-grained evidence can only help with highly limited inference violation, \ie model mismatch, and it is hard for output-based verification to detect other types of inference integrity violations.

Unlike output-based verification, AFTUNE can inspect internal execution, but must bear the execution cost of recomputation~\citep{AFTUNE}.
AFTUNE tracks executions on GPUs and samples a small part of computation to put onto TEE to perform recomputation as verification, where its detection capability heavily depends on sampling rates and size of sampled area.
As AFTUNE's recomputation happens on CPU TEE with the precision of FP32, the computational performance is poor, especially at a high sampling rate.

Proof-based verification as an alternative leverages zero-knowledge proof (ZKP) to generate a proof for all computation in LLM inference, where a third party can check if the proof (\ie computation) is true without knowing any information about LLM inference itself.
Although this kind of method is privacy-friendly and its proof has completeness and soundness, \ie an invalid proof has very little chance of being verified, its computational cost is overwhelmingly exorbitant. For GPT-2 Small (155M), it takes about 750 seconds to generate a proof for a 32-token long sequence~\citep{spain2026}.


We compare these approaches with \tool on the six violation types from \S\ref{sec:integrity-violations} (Table~\ref{tab:detect-capability}; details in \S\ref{sec:evaluation}). LLMmap adds no serving cost but detects only model mismatch, and still reports false positives of up to 3.1\%. DeepProve detects most violation types but misses configuration mismatch, and its proof generation is orders of magnitude slower than inference. AFTUNE also misses configuration mismatch, because the resulting numerical deviation falls within its tolerance, and its false positive rate reaches 3.25\%. \tool detects all six types without false positives, and its full verification policy still runs 2.1--6.6$\times$ faster than the provider serves the same requests.

\subsection{Threat Model}
\label{sec:threat-model}

We consider the client to be one who outsources LLM inference to an untrusted provider and verifies its execution on a trusted server.
There is an agreement between the client and the untrusted provider in which the client specifies the model version, service configuration, and generation rules.
Additionally, the client has a trusted server that holds an identical hardware setup, LLM, and other configurations.
In verification, the only trusted inputs are the final token sequence and sampling metadata. Both are collected from the user.
As for other provider-side state, such as hidden states and KV cache, there is no guarantee on the data integrity.

We consider a misbehaving or compromised provider that may alter inference execution while attempting to evade verification.
For example, the provider may use an inferior, smaller model to handle several requests, and after the generation completes, use the original model to counterfeit execution states of the entire sequence.
In this process, the provider does not know anything about the regions that will be sampled for verification in advance.

\tool aims to detect violations through policy-selected checks, with detection coverage determined by the checking methods and sampled regions.
A policy that aims to ensure sampling integrity may require hidden states from the provider as its input, recomputing the last few model layers to get logits, followed by reproducing the entire sampling process token-by-token, in which any token mismatch indicates the failure of verification.
Another policy that aims to detect KV cache state mismatches only needs to take the final token sequence collected from users as its input. It recomputes the first several model layers and then performs an exact comparison against provider-side states. Any bit-wise mismatch leads to the failure of verification.
These two policies have different sampled regions and checking methods, but both policies trust the provider for the integrity of the data it provides.
Although \tool's goal is to detect inference integrity violations, detecting violations triggered by failures in output delivery (\eg streaming output token missing due to network conditions) or compromise of the trusted server is not within \tool's scope.

\section{\tool Overview}
\label{sec:overview}

\vspace{1em}
\subsection{Design Rationale}
\label{sec:overview:rationale}

Given the inference system, LLM weights, input prompts, and sampling parameters, a request's inference result is fixed under deterministic inference settings. What the provider does is merely manifest the pre-destined trajectory, and what the verifier does is recomputation to check for any deviation in the trajectory. Any mismatch in recomputation leads to the failure of verification.

\tool proposes leveraging the distinction between prefill and decode in LLM inference to achieve efficient recomputation. When generation is complete, all data and information are available to the client, the client thus can perform one prefill operation to recompute any area it desires instead of replaying inference through token-by-token decoding.

\tool's design is motivated by this shared behavior of sampling and recomputing in the verification. In \tool, verification policies are separate from the execution mechanism. A user-defined policy operates on an abstract verification region, where \tool first maps abstract regions to a concrete sequence instance and \tool's underlying scheduler and verification will function accordingly in an efficient way.


\begin{figure}[h]
\centering
\includegraphics[width=\columnwidth]{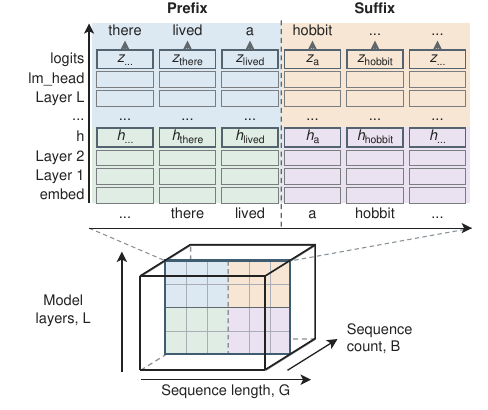}
\caption{Verification space as a cube spanned by model layers, sequence length, and sequence counts.}
\label{fig:verification-abstraction}
\vspace{-1em}
\end{figure}

\subsection{Verification Regions}
\label{sec:overview:regions}

In \tool, the verification space has three dimensions: layer, token, and sequence, which can be seen as a cube, as illustrated in Figure~\ref{fig:verification-abstraction}.
A policy can demand multiple areas for verification, in which each verification area is a 2-D rectangle on the token dimension and the model layer dimension, such as blocks marked in different colors in Figure~\ref{fig:verification-abstraction}.
When policies are applied to a request, the size and shape of verification regions can be determined, and their required inputs, the check method, and verification costs can be deduced. With these informative metadata, \tool can schedule data transfer and computation tasks to maximize verification efficiency.

\subsection{System Overview}
\label{sec:overview:workflow}

\begin{figure}[h]
\centering
\includegraphics[width=\columnwidth]{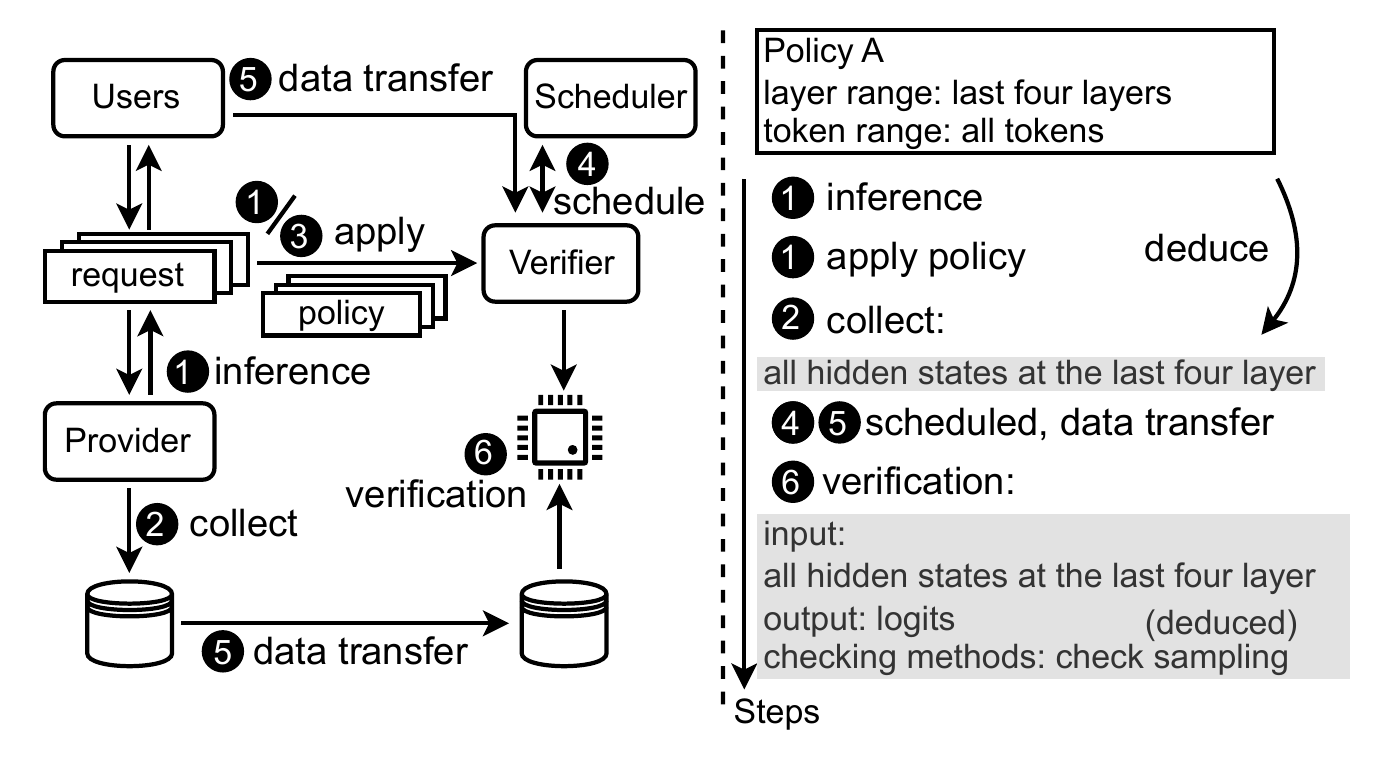}
\caption{Overview of \tool's workflow.}
\label{fig:system-overview}
\vspace{-1em}
\end{figure}

We show \tool's workflow in Figure~\ref{fig:system-overview}. There are three parties in \tool: a user, a provider, and a trusted verifier. In the beginning, users send requests to the provider for LLM inference, where the configured policy could step in at this moment (\ding{182}) or after inference completes (\ding{184}) to check if it is applied to the requests. During the inference (\ding{183}), \tool keeps collecting the execution states (\eg hidden states in certain layers or KV cache). When the inference completes (\ding{184}), verification metadata, such as whether the request needs to be verified and which areas of this request need to be verified, will be sent to the trusted verifier. Then, the verifier schedules a sequence of jobs for data transfer and computation (\ding{185}) that has the lowest estimated makespan. After that, \tool executes the scheduled jobs of data transfer (\ding{186}) and verification (\ding{187}), where the computation and communication jobs are overlapped to shorten the makespan. In the verification, the trusted verifier uses the collected execution states to perform recomputation. In Figure~\ref{fig:system-overview}, the output of recomputation in policy A is logits, so instead of bit-wise comparing logits, \tool selects a better check method (\ie reproducing sampling). Any mismatch between user's received tokens and recomputation results immediately leads to the failure of verification.

\vspace{-1em}

\section{Design} 

\label{sec:design}
In this section, we describe the design of \tool. We first introduce how \tool practices reproducible deterministic inference to support recomputation-based verification. Then, we elaborate on the design of \tool's policy-based verification, particularly how the policy separates from the underlying execution, how \tool deduces verification costs from a given policy, and how \tool minimizes the makespan of verification tasks. Additionally, we introduce several key optimizations in \tool that help lower runtime overhead.

\subsection{Reproducible Deterministic Inference}
\label{sec:design:mechanism}

\tool ensures reproducible computation by strictly aligning hardware setup and runtime environment between the provider and verifier.
For hardware, \tool requires the verifier to have at least one instance that is identical to the provider.
For runtime environment, \tool first uses containerization to eliminate differences in dependencies and the operating system. Both the provider and the verifier use the same image, and \tool only attaches hook functions to certain execution paths to adapt the identical image to serve different roles, \ie provider and verifier. Secondly, batch-invariant kernels are enforced across the provider and verifier to eliminate non-determinism brought by shape-specific kernel optimization, ensuring that the result of floating-point number computation is consistent in different parties.
In the last, \tool aligns PRNG's states and behaviors, making sure the sampler has the exact behavior no matter when processing requests in the provider-side inference or performing verifier-side verification.

\subsection{Policy-based Verification}
\tool separates policy definition from the underlying execution, achieving model-agnostic resource management. As discussed in \S\ref{sec:overview:regions}, \tool uses a unified abstraction to depict the verification space (Figure~\ref{fig:verification-abstraction}). \tool's policy only needs to operate on this abstraction and doesn't require knowledge about the model itself or the underlying executions. The disentanglement facilitates policy development, empowering the policy with flexibility while being able to exploit optimization opportunities through the unified abstraction on verification regions.  

\subsubsection{\tool API for Policies}
\tool defines a set of API that describe the behaviors of policies.
As shown in Figure~\ref{fig:espeon-api}, a policy only needs to specify which sequence should be verified (\ie \texttt{check}) and which areas of this sequence need to be verified (\ie \texttt{regions}).
It is noted that one request can have multiple policies that come into effect, and one policy can request verification for multiple regions.
There is naturally an optimization opportunity for \tool to reduce data transfer and recomputation costs by trying to merge different verification regions.
Therefore, each policy also needs to indicate whether their specifying verification regions can be merged with other regions or covered by a larger region.

\begin{figure}
\begin{python}
class TokenLayerRegion:
  token_start_idx, token_end_idx: int
  layer_start_idx, layer_end_idx: int

class AevumPolicy:
  def __init__(self, configs):
    self.can_be_merged = True  # or False
    self.can_be_covered = True # or False
    ...

  def check(self, request_metadata)
    -> bool:
    """
    Decide whether this request should 
    be verified or not per its metadata.
    """
    ...

  def regions(self, request_metadata) 
    -> List[TokenLayerRegion]:
    """
    Decide which areas in sequence should 
    be verified per request's metadata.
    """
    ...
\end{python}
\vspace{-1em}
\caption{\tool policy APIs.}
\label{fig:espeon-api}
\vspace{-1em}
\end{figure}

\subsubsection{Verification Costs}
\tool can deduce a request's verification costs when its verification regions are finalized.
This is enabled by the characteristics of verification workloads, \ie prefill operations.
For example, for a region that covers the last four model layers of all tokens in the sequence, \tool can deduce that it needs all hidden states before the last four model layers as verification inputs, the size of the required hidden states can be calculated through: $hidden\_size\times num\_tokens\times dtype\_size$. Since the verification region covers the last model layer, \tool can deduce that the check method for verification can be the sampling replay. When the region does not reach the last model layer, \tool will choose to compare the hash of recomputed hidden states against provider-side data. Moreover, \tool can also deduce the computation cost (\eg FLOPS) according to the region size.

\tool optimizes verification costs by rearranging verification regions.
For a request that has multiple verification regions, and some of which overlap, \tool first obtains the union of all regions. Then, the whole region is partitioned into multiple smaller, non-overlapping regions, from which \tool removes redundant verification areas. The partition criterion is subject to system performance bottleneck. If the network bandwidth between the provider and verifier is a performance bottleneck, the partition will try to avoid creating a verification region that requires hidden state transfer or KV cache transfer, resulting in better system performance.

\subsubsection{Scheduling}
\tool exploits compute-communication overlapping opportunities to optimize overall system performance.
\tool's verification pipeline can be depicted as two stages: data transfer and computation. Every verification task needs to go through this.
The scheduling problem in our scenario is a typical flow shop scheduling problem (FSSP); specifically, it is a two-machine flow shop scheduling problem.

According to Johnson's rule~\citep{Johnsons-Rule}, there exists an optimal sequence of our verification tasks that has the shortest makespan. However, subject to limitations such as the difficulty in estimating the real cost when enabling batching, we only used the Johnson-based scheduling heuristic here. 
Before applying Johnson's rule, we need to know the time spent on data transfer and computation for each task.
For the data transfer part, it is easy to estimate once the network bandwidth and the required data transfer size are given.
In \tool, computation in the verification task is a prefill operation, which is compute-bound.
Therefore, we can make a good estimation based on the verifier's peak throughput derived from benchmarks and the computation required for the verification task.



\subsection{Optimization}

\subsubsection{Efficient Execution State Recording}
On the provider-side, \tool reduces execution state recording overhead through asynchronous KV cache offloading and carefully-designed hidden states offloading operators. It does not break any existing optimization; thus, it introduces insignificant overhead.
There are two execution states that policies may need to record, \ie KV cache and hidden states. \tool processes them differently according to their lifetime and the policy's demand. 

For the KV cache, \tool uses asynchronous KV cache offloading to hide data transfer costs.
KV cache is usually stored in a fixed memory area. Its lifetime is at least equal to the request's lifetime, and sometimes it may remain in memory even after the request expires.
Therefore, \tool will do nothing to KV cache during the inference. When the inference comes to an end, \tool gets this request's verification regions.
If there are no verification regions that demand the KV cache, \tool will do nothing.
Otherwise, \tool uses asynchronous KV cache offloading that transfers the KV cache to CPU memory and subsequently to the file systems.
The whole process runs in the background and does not touch the critical path of the inference.

For hidden states, \tool carefully designs hidden state copying operators to adapt to the static computation graph, ensuring that \tool's recording of hidden states does not break existing optimizations.
Hidden states are mostly temporary variables, and their lifetime is particularly ephemeral, especially when enabling a static computation graph, in which their memory may be reused after their lifetime has passed.
Therefore, \tool must take action to copy this data during the inference.
A naive implementation may use if-else statements on the critical path to check whether a hidden state needs to be transferred. If needed, a copy operator would step in.
However, such a naive implementation leads to a dynamic computation graph, which not only introduces exorbitant kernel launch costs but also invalidates static computation graph optimizations, like kernel fusing. Instead, \tool puts the copy operator at the beginning of each (or every-n) decoder block, in which the if-else checks are performed, ensuring that the computation graph remains static. All the copy operators have one shared argument that is used to control which hidden state should be dumped. The argument has a fixed memory address and is initialized when the inference engine prepares the metadata for the current step. Additionally, this copy operator is placed in different streams and thus detaches from the critical path. 

\subsubsection{Load-balancing}

Under tensor parallelism, \tool introduces load-balancing for both provider and verifier to seek maximal efficiency. For the provider, when a new request arrives, \tool assigns its hidden state dumping job to one of the TP processes that has the least workload. This can make the best use of the PCIe bus to avoid overloading the TP process of rank 0. For the verifier, \tool also distributes the final checking (\ie reproducing sampling or bit-wise comparing hidden states) to different TP ranks to maximize the throughput.



\begin{figure*}[t]
\centering
\includegraphics[width=\linewidth]{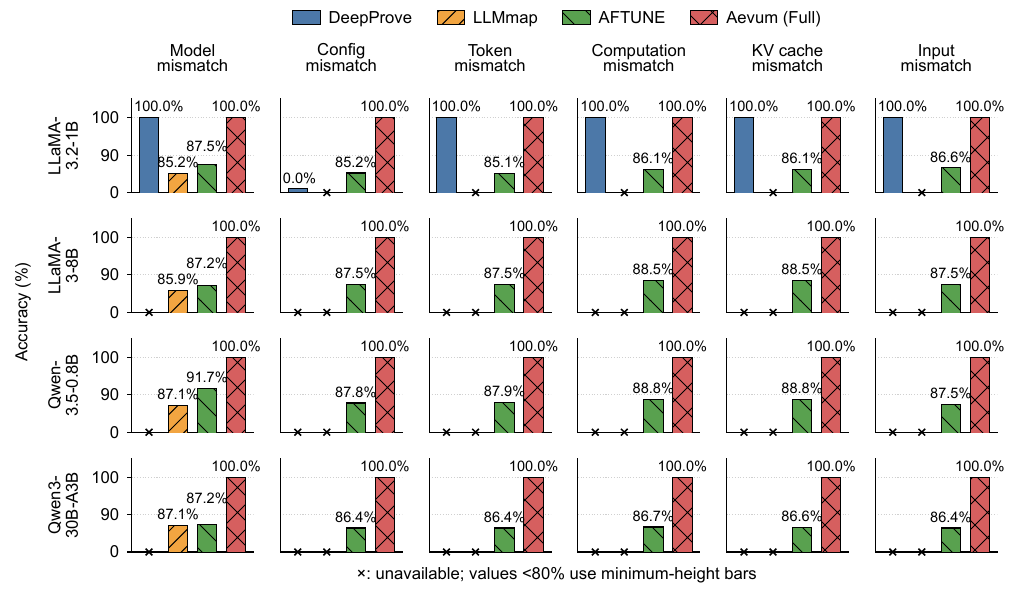}
\caption{Accuracy of detecting each type of violation.}
\label{fig:accuracy}
\vspace{1em}
\end{figure*}

\section{Evaluation}
\label{sec:evaluation}

In this section, we carry out a set of experiments to comprehensively evaluate \tool regarding its capabilities, accuracy, serving overhead, and verification performance.

\subsection{Setup}
\textbf{Models:} We use LLMs of different size from LLaMA family and Qwen family to demonstrate \tool's generality. The models are LLaMA-3.2-1B, LLaMA-3-8B, Qwen3.5-0.8B, and Qwen3-30B-A3B, which includes different attention and FFN variants.

\textbf{Baselines:} We compare our \tool against three baselines. The first baseline is the latest proof-based LLM inference verification method, DeepProve~\citep{DeepProve}. The second one is output-based, LLMmap~\citep{LLMmap}. The last baseline is a recomputation-based verification method, AFTUNE~\citep{AFTUNE} with $B_{L}=4$ and sampling rate $\pi=8\%$. All these baseline methods are faithfully adapted to support the models in our experiments.

\textbf{Implementation:} \tool is implemented based on vLLM v0.27.0, and the official image we use in our experiments comes from Docker Hub\footnote{: https://hub.docker.com/layers/vllm/vllm-openai/v0.27.0}. As for reproducibility, batch-invariant kernels are enforced, and we use two servers that have identical setups to act as \textit{provider} and \textit{verifier}.

\textbf{Hardware:} Experiments run on a server that has AMD EPYC 9554 CPU and has four NVIDIA H100 GPUs. The memory budget for proof-based methods is set to 512 GBs.

\subsection{Verification Performance}
We evaluated \tool's verification capabilities on the six violation types reported in our collected cases. In the experiment, there is a total of 256 requests, with 32 prefill tokens and 96 output tokens, of which only 32 out of 256 have inference integrity violations. For these 32 requests, we simulated and injected different types of violations, whose introduction is as below.

\begin{table}[hb]
\centering
\setlength{\tabcolsep}{0.8ex}
\resizebox{\linewidth}{!}{
\begin{tabular}{r|cccc}
\toprule
Violation type & DeepProve & LLMmap & AFTUNE & \tool \\
\midrule
Model mismatch & \cmark & \cmark & \cmark & \cmark \\
Config mismatch & \xmark & \xmark & \xmark & \cmark \\
Token mismatch & \cmark & \xmark & \cmark & \cmark \\
Computation mismatch & \cmark & \xmark & \cmark & \cmark \\ 
KV cache mismatch & \cmark & \xmark & \cmark & \cmark \\
Input mismatch & \cmark & \xmark & \cmark & \cmark \\
\bottomrule
\end{tabular}
}
\caption{Verification performance for six LLM inference integrity violation types.}
\label{tab:detect-capability}
\end{table}

\begin{itemize}[leftmargin=1em]
\item \textbf{Model Mistmatch:} Use an alternative model to serve the request. If applicable, tested methods receive execution states recomputed by the original model.
\item \textbf{Config Mismatch:} Use another server to generate to simulate the device mis-routing.
\item \textbf{Token Mismatch:} At a random decode step, the provider ignores the sampler's decision and alters the next token.
\item \textbf{Computation Mismatch:} At a random decode step, altering the sign of one value in MLP's output hidden states.
\item \textbf{KV Cache Mismatch:} At a random decode step, the request uses KV cache from another request.
\item \textbf{Input Mismatch:} Removing or reordering the input prompt of a request.
\end{itemize}

In Table~\ref{tab:detect-capability}, we report the capabilities of different methods to detect each type of violation.
As shown in the table, the output-based verification method, LLMmap, can only detect inference integrity violations when the model mismatches. For proof-based verification, DeepProve can detect violations in most scenarios, but not in cases of serving configuration mismatches. It also applies to AFTUNE, which tolerates numerical errors, making it incapable of detecting such fine-grained violations. As for \tool, since it is built upon reproducible deterministic inference, \tool can detect such fine-grained violations, where the only observable difference is the floating-point number rounding error.

We report the accuracy of different methods to detect each type of violation in Figure~\ref{fig:accuracy}. In which DeepProve encountered out-of-memory issues for all models except LLaMA-3.2-1B, and LLMmap is incapable of detecting all inference integrity violations other than model mismatch. As shown in the figure, our \tool's full verification achieves outstanding overall performance compared to other baselines. For AFTUNE, its average accuracy is about 87\% whereas our \tool achieves 100\%.

\begin{figure}[t]
\centering
\includegraphics[width=\linewidth]{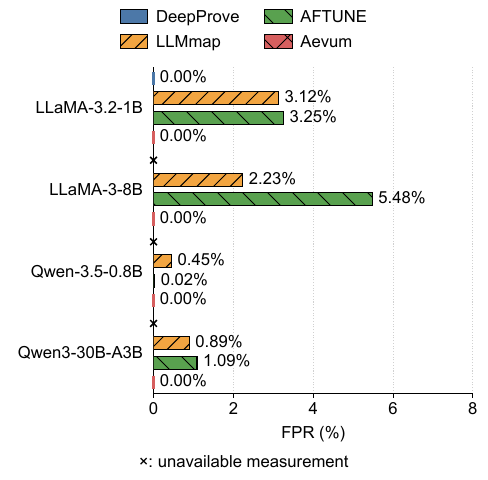}
\caption{False positive rates of verification methods.}
\label{fig:FPR}
\end{figure}

\begin{figure}
\centering
\includegraphics[width=\linewidth]{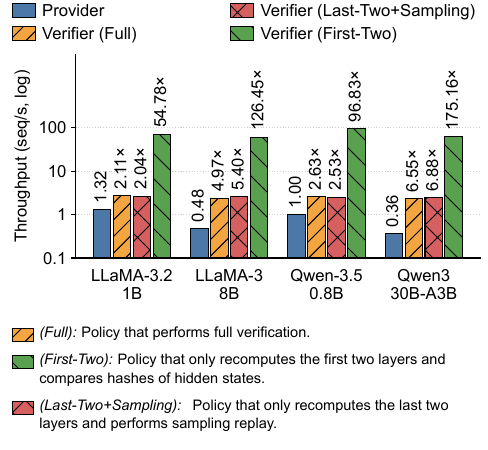}
\caption{\tool's verification performance, in which there is no tensor parallelism.
}
\label{fig:speed-up}
\end{figure}

Additionally, we report the false positive rates of each method in Figure~\ref{fig:FPR}. In which DeepProve has out-of-memory issues for all models other than LLaMA-3.2-1B. As shown in the figure, both LLMmap and AFTUNE report false positives. When model size increases, AFTUNE exhibits a rising trend in its false positive rate even though it uses fp32 for both inference and recomputation.
In comparison, our \tool based on reproducible deterministic inference guarantees bit-wise match computation results, fundamentally eliminating false positives.

\subsection{System Performance}
One goal of \tool is to achieve good system performance. In this subsection, we evaluate \tool's overhead and the effectiveness of our design in terms of performance.

\subsubsection{Verification Performance}
Verification in \tool is highly efficient, achieving a significant speed-up compared to the provider's throughput. We use 256 requests that have a prompt length of 128 and 2048 tokens to decode to test the provider serving time and the verification time. The mean throughput of three repeated experiments is reported in Figure~\ref{fig:speed-up}. In the figure also includes two other policies that are used to detect violations of model mismatch, token selection mismatch, and KV cache mismatch, respectively. As shown in the figure, \tool verifier that runs full verification policy easily achieves 6.55$\times$ speed up against the provider's throughput.

For policies tailored to detect specific violations, different policies have significant performance gaps. For \textit{First-Two} (for KV cache mismatch), since its inputs (token ids) and outputs (hash) do not involve heavy CPU-GPU data communication, the verification is incredibly fast. However, for the policy \textit{Last-Two+Sampling} (for model mismatch and token mismatch), even though it also only recomputes two layers, its performance significantly suffers from the sampling replay, which is a performance bottleneck when there is no load-balancing under a single GPU setting. It is noted that both policies are built based on the assumed integrity of provider-side hidden states. In comparison, AFTUNE uses CPU with fp32 for recomputation, its verification throughputs on LLaMA-3.2-1B and Qwen-3.5-0.8B are just 0.28 req/s and 0.33 req/s, respectively. \tool's full verification achieves about $10\times$ speedup against AFTUNE.

\subsubsection{Provider's Overhead}
\begin{figure}[t]
\centering
\includegraphics[width=\linewidth]{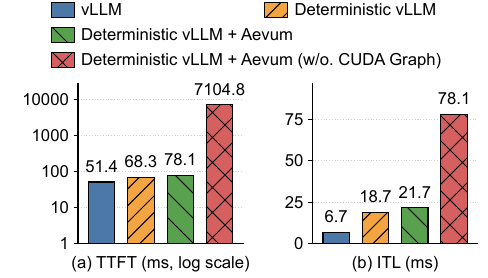}
\caption{\tool's overhead (Qwen3-30B-A3B, TP=4).}
\label{fig:provider-overhead}
\end{figure}

In addition to the costs brought by batch-invariant kernels, \tool achieves insignificant overhead for providers. We tested time-to-first-token (TTFT) and inter-token-latency (ITL) in LLM serving on Qwen3-30B-A3B (TP=4), with 256 requests (prefills=512, decode=128) at a request rate of 4 sequences per second. We report the mean values of three repeated experiments in Figure~\ref{fig:provider-overhead}. For \tool, hidden states are dumped every 4 decoder blocks. Particularly, we held an ablation study here to demonstrate the effectiveness of \tool design, where the red bar (\textit{w/o. CUDA Graph}) uses naive hidden state copying operators that result in a dynamic computation graph. As shown in the figure, the naive design suffers from prohibitive performance costs, whereas \tool design only has negligible overhead.

\section{Related Work}
\label{sec:related-work}



\paragraph{LLM inference verification.} Output-based methods such as LLMmap~\cite{LLMmap} fingerprint a model from its responses to crafted probes, which is cheap but can only detect model substitution. Proof-based methods~\cite{zkml, zeno, zkLLM, spain2026, DeepProve} offer strong guarantees, but proof generation remains prohibitively expensive even for small models. Recomputation-based methods such as TOPLOC~\cite{TOPLOC}, AFTUNE~\cite{AFTUNE}, and TAO~\cite{TAO} re-execute selected computations on a trusted party, but accept discrepancies within numerical tolerances to absorb nondeterminism, so subtle violations can escape detection. \tool instead relies on exact replay, which closes this tolerance gap, and coordinates multiple verification policies in a shared runtime to keep broad coverage affordable.

\paragraph{Deterministic LLM inference.} Thinking Machines Lab~\cite{thinking-machine-batch-invariant} attributes nondeterminism in LLM serving mainly to the lack of batch invariance and provides batch-invariant kernels, which vLLM~\cite{vllm-batch-invariant} and SGLang~\cite{sglang-deterministic} have since adopted. LLM-42~\cite{llm42} avoids the cost of these kernels by verifying and rolling back tokens decoded on a nondeterministic fast path, and Cankaya~\cite{bit-exact} achieves bit-exact recomputation without determinism flags when the verifier has enough information to reproduce the provider's execution. EigenAI~\cite{eigenai} builds on deterministic inference to verify outputs by full re-execution and byte-equality checks. \tool also builds on deterministic inference, but makes replay cheap by replacing token-by-token decoding with a single prefill pass and replaying only the regions selected by verification policies.
\section{Conclusion}
\label{sec:conclusion}

We presented \tool, a framework that verifies LLM inference integrity through exact deterministic replay. \tool replaces token-by-token decoding with a single prefill pass, replays only the layer--token regions selected by user-defined policies, and coordinates these policies in a shared runtime that schedules data transfer and recomputation to minimize makespan. On the provider side, its state-copy operators record execution states without breaking CUDA Graphs and existing optimizations. Across four models from different architectures that have different size, \tool detects all six classes of integrity violations from our study of real-world cases without false positives, verifies requests 2.1--6.6$\times$ faster than the provider serves them under full verification and up to 175$\times$ faster with certain policies tailored to detect specific violations, and adds little overhead on top of deterministic serving.

\newpage

\bibliographystyle{mlsys2025}
\bibliography{bib/references}

\section*{AI Usage Disclosure}
No AI tools are used for research ideation, literature search, experimental design, core system implementation, or manuscript writing. Only OpenAI Codex was used solely to assist with experimental execution, specifically for generating auxiliary experimental scripts, monitoring experiment runs, and collecting and aggregating experimental results.

\end{document}